\documentclass[letterpaper]{article} 
\usepackage{aaai2027}  
\usepackage[hyphens]{url}  
\usepackage{graphicx} 
\usepackage{natbib}  
\usepackage{caption} 
\usepackage{algorithm}
\usepackage{algorithmic}
\usepackage{booktabs}
\usepackage{multirow}
\usepackage{graphicx}
\usepackage{amssymb}
\usepackage{newfloat}
\usepackage{listings}
\DeclareCaptionStyle{ruled}{labelfont=normalfont,labelsep=colon,strut=off} 
\floatstyle{ruled}
\newfloat{listing}{tb}{lst}{}
\floatname{listing}{Listing}

\usepackage{booktabs}

\title{ConceptAttack: Concept-Wise Optimization for Black-Box Adversarial Attacks on Large Vision-Language Models}
\author{
    Xulin Chen\textsuperscript{\rm 1}, R\'{e}mi A. Chou\textsuperscript{\rm 1}\corresponding\\
}
\affiliations{
    \textsuperscript{\rm 1}Department of Computer Science and Engineering,
University of Texas at Arlington, Arlington, TX 76019, USA\\

    xxc6289@mavs.uta.edu, remi.chou@uta.edu
}

\begin{document}

\maketitle

\begin{abstract}
Targeted adversarial attacks on Large Vision-Language Models (LVLMs) remain challenging because the target text typically consists of multiple complementary semantic concepts, such as objects and actions (or states). Existing transfer-based attacks, however, optimize perturbations at the image or crop granularity, creating an optimization granularity mismatch between the compositional attack objective and the optimization units. To address this limitation, we propose \textbf{ConceptAttack}, a novel black-box adversarial attack framework that reformulates targeted attacks as \emph{concept-wise optimization}. Specifically, ConceptAttack decomposes the attack objective into complementary semantic concepts and realizes concept-wise optimization through three components: Uncertainty-Aware Concept Localization (UCL), which maintains multiple candidate localization hypotheses for stochastic optimization; Concept-Guided Perturbation Gating (CPG), which allocates perturbation optimization to concept-relevant regions; and Concept-Guided Non-Uniform Resampling (CNR), which enables context-preserving multi-scale concept optimization through concept-conditioned sampling-density modulation. Extensive experiments on multiple open-source and commercial LVLMs demonstrate that ConceptAttack consistently outperforms state-of-the-art black-box attack methods. Comprehensive ablation studies further verify the effectiveness of each proposed component and validate the proposed concept-wise optimization paradigm.
\end{abstract}

\begin{links}
    \link{Code}{https://github.com/XulinChen/ConceptAttack.git}
\end{links}

\section{1 Introduction}

Large Vision-Language Models (LVLMs) have achieved remarkable success across a wide range of multimodal tasks, including visual question answering, image captioning, and visual reasoning~\cite{li2023blip2,liu2023visual,chen2024internvl}. Their rapid deployment in real-world applications has also raised growing concerns about adversarial robustness, as imperceptible perturbations can manipulate model outputs. Among existing attack settings, targeted adversarial attacks are particularly challenging because they require the model to generate a user-specified target response rather than merely producing an incorrect prediction. Unlike targeted attacks on conventional image classification models\cite{carlini2017towards}, which typically modify a single semantic concept (e.g., changing the prediction from cat to dog), the target text in LVLM attacks usually consists of compositional semantic concepts. For example, the target description "a dog in the river" simultaneously specifies both the target object (dog) and the target state (in the river). Consequently, successful attacks require manipulating multiple semantic concepts during adversarial optimization.

\begin{figure}[t]
  \centering
   \includegraphics[width=0.75\linewidth]{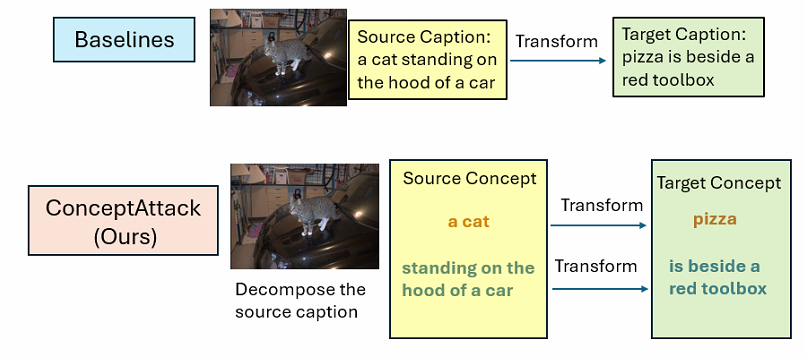}

   \caption{Comparison of optimization granularity.
}
   \label{fig:concept_vis}
\end{figure}

\begin{figure}[t]
  \centering
   \includegraphics[width=0.9\linewidth]{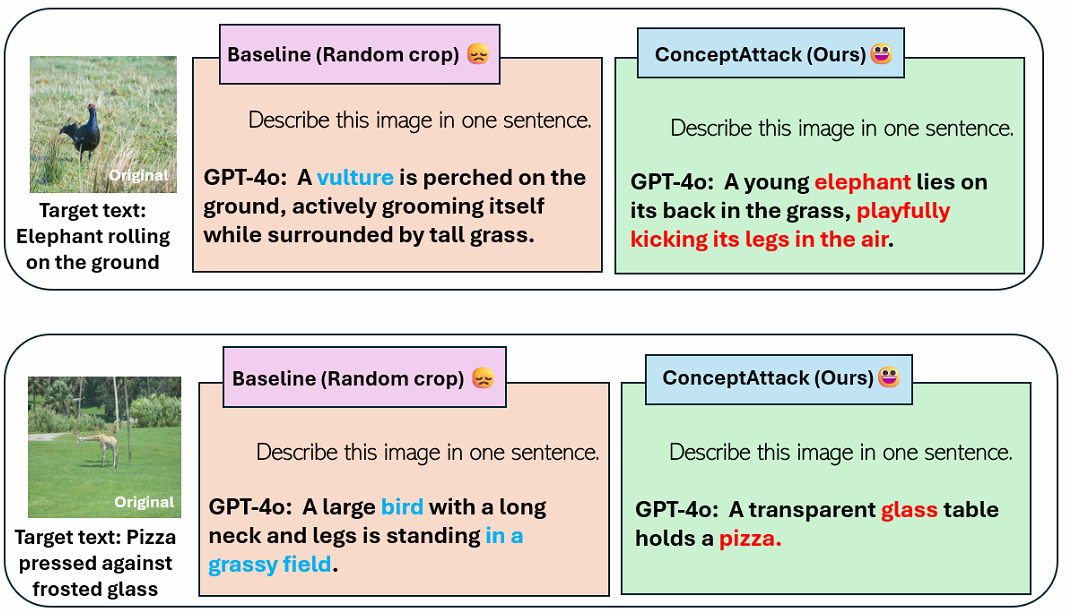}

   \caption{
Representative failure cases of recent baseline random crop (M-Attack\cite{li2025frustratingly}).
Our ConceptAttack successfully manipulates multiple compositional concepts through concept-wise optimization.
}
   \label{fig:fail_case}
\end{figure}

Existing transfer-based targeted attacks on LVLMs have explored diverse perturbation optimization strategies, including global semantic alignment\cite{zhao2023evaluating}, local crop matching\cite{li2025frustratingly}, diffusion guidance\cite{10812818}, and controllable attack\cite{nie2026vattack}, with recent methods such as M-Attack\cite{li2025frustratingly} adopting perturbation optimization over randomly cropped image regions. Despite their different optimization strategies, these methods all operate at the image or crop granularity. As illustrated in Fig.~\ref{fig:concept_vis}, existing methods directly optimize the entire image or cropped regions toward the target text, without explicitly decomposing the target semantics into individual optimization objectives. Consequently, multiple semantic concepts are coupled within a single optimization process, making it difficult to simultaneously manipulate different concepts. This limitation is evident in the failure cases shown in Fig. ~\ref{fig:fail_case}, where the crop-based attack fails to jointly manipulate the target object and the target action (or state). We refer to this inconsistency between the compositional attack objective and the optimization units adopted by existing methods as the optimization granularity mismatch.

To address the optimization granularity mismatch, we propose ConceptAttack, a novel black-box adversarial attack framework that reformulates targeted attacks as concept-wise optimization. Instead of optimizing perturbations toward the entire target text, ConceptAttack first decomposes the source caption into two complementary semantic concepts—an object and an action (or state)—and localizes their corresponding image regions using concept-guided segmentation. It then formulates concept-wise optimization objectives, enabling the object concept and the action (or state) concept to be jointly optimized toward their corresponding target concepts through a shared adversarial perturbation. By explicitly aligning optimization units with the semantic structure of the attack objective, ConceptAttack transforms perturbation optimization from image-centric optimization into concept-centric optimization. 

Realizing concept-wise optimization first requires determining where each optimization unit should be localized. A straightforward realization is to directly optimize perturbations using the segmentation masks produced by SAM3\cite{carion2025sam3}. However, concept-queried segmentation naturally produces multiple plausible localization hypotheses, each corresponding to a different spatial interpretation of the queried semantic concept. Rather than selecting a single prediction, we propose Uncertainty-Aware Concept Localization (UCL), which constructs a candidate localization pool considering segmentation confidence. During perturbation optimization, UCL stochastically samples localization hypotheses from the candidate pool, exposing optimization to diverse yet reliable concept interpretations and thereby improving attack transferability.

Once the optimization units have been reliably localized, the next question is how they should be presented during perturbation optimization. Since semantic concepts are inherently embedded within the global image context and exhibit meaningful visual patterns at different spatial scales, concept-wise optimization should preserve the surrounding spatial context while enabling concepts to be optimized across multiple observation scales. To this end, we jointly introduce Concept-Guided Perturbation Gating (CPG) and Concept-Guided Non-Uniform Resampling (CNR). CPG allocates the perturbation budget to concept-relevant regions without discarding the remaining image, while CNR adaptively modulates concept-conditioned sampling density, enabling context-preserving multi-scale concept optimization. 

\begin{figure}[t]
  \centering
   \includegraphics[width=0.9\linewidth]{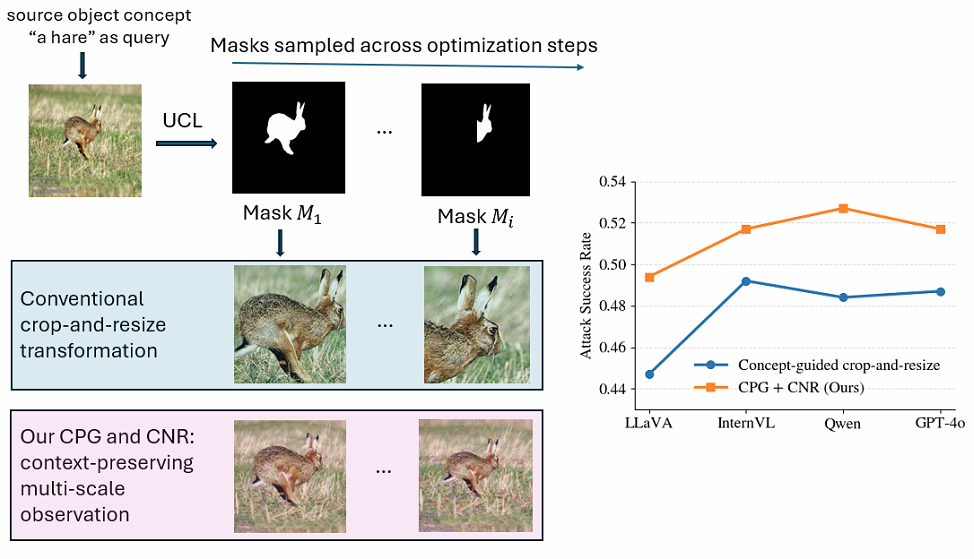}

   \caption{Comparison between concept-guided crop-and-resize and our CPG-and-CNR-based optimization. CPG and CNR enable context-preserving, multi-scale concept optimization, improving consistency between optimization and inference and yielding higher attack success rates across LVLMs.}
   \label{fig:third}
\end{figure}

Compared with the conventional crop-and-resize transformation, which enlarges concept-related regions by discarding the surrounding image context before resizing, CPG and CNR preserve spatial context, resulting in greater consistency between optimization and inference, as illustrated in Fig.~\ref{fig:third}. This intuitive advantage translates into consistently higher attack success rates than concept-guided crop-and-resize.
Our main contributions are summarized as follows.
\begin{itemize}
    \item We propose \textbf{ConceptAttack}, a novel black-box adversarial attack framework that reformulates targeted attacks on LVLMs as concept-wise optimization, addressing the optimization granularity mismatch between compositional attack objectives and image-level optimization units.
    
    \item We realize concept-wise optimization through three complementary components: Uncertainty-Aware Concept Localization (UCL), Concept-Guided Perturbation Gating (CPG), and Concept-Guided Non-Uniform Resampling (CNR).
    
    \item Extensive experiments on both open-source and commercial LVLMs demonstrate that ConceptAttack consistently outperforms state-of-the-art black-box attacks, while comprehensive ablation studies validate the effectiveness of each component and the proposed concept-wise optimization paradigm.
\end{itemize}

\section{2 Related Work}

\subsection{2.1 Transfer-Based Adversarial Attacks on LVLMs.}

Unlike white-box attacks that require access to victim-model gradients, transfer-based attacks craft adversarial examples on surrogates for transfer to inaccessible LVLMs. AttackVLM~\cite{zhao2023evaluating} aligns visual features, SSA-CWA~\cite{dong2023robust} combines spectral augmentation with common-weakness optimization, and AdvDiffVLM~\cite{10812818} generates adversarial images through diffusion models. M-Attack~\cite{li2025frustratingly} enhances local semantics via random crops, while V-Attack~\cite{nie2026vattack} manipulates value features for local concept control. In contrast, our method treats individual concepts as optimization units, separately manipulating the object and action/state in a compositional objective.

\subsection{2.2 Non-Uniform Image Resampling}

Differentiable image resampling spatially transforms images through sampling grids while preserving gradient propagation. Learning to Zoom~\cite{recasens2018learning} magnifies salient regions for gaze estimation and fine-grained classification, while Learning to Zoom and Unzoom~\cite{thavamani2023learning} restores spatial correspondence for detection and segmentation. ZoomTrack~\cite{kou2023zoomtrack} employs target-aware non-uniform resizing for efficient visual tracking. To the best of our knowledge, we are the first to introduce concept-guided non-uniform resampling for transfer-based attacks on LVLMs.

\begin{figure*}[t]
    \centering
    \includegraphics[width=0.83\textwidth]{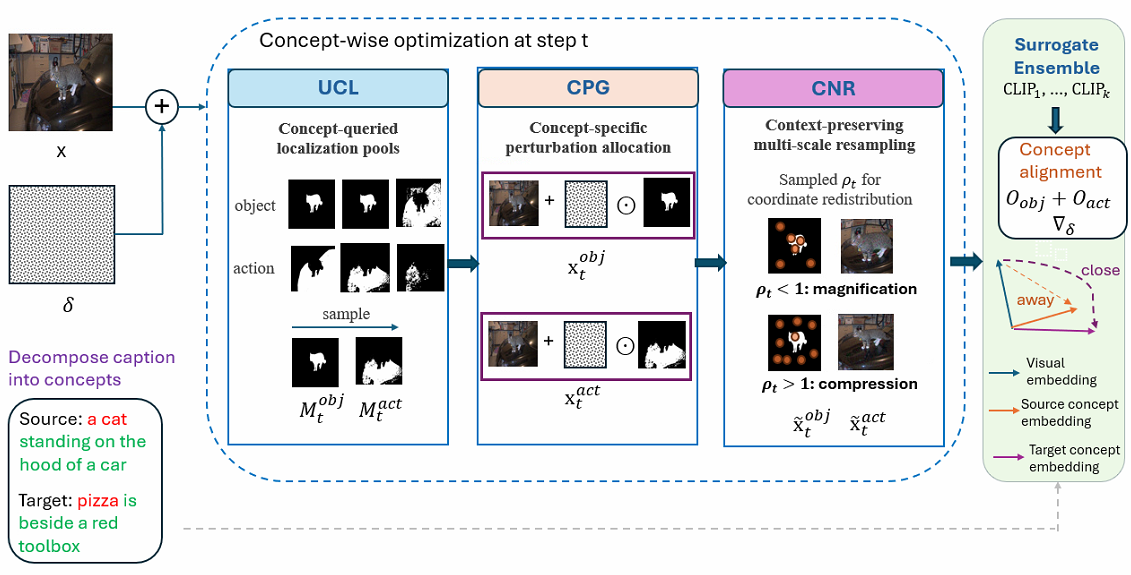}
    \caption{Overall framework of ConceptAttack.
    Source and target captions are decomposed into object and action (or state)
    concepts. UCL samples concept-localization hypotheses, CPG gates the perturbation using the sampled masks, and CNR generates context-preserving multi-scale observations. An ensemble of surrogate models jointly optimizes
    the concept-wise objectives to update the shared perturbation.}
    \label{fig:framework}
\end{figure*}

\section{3 Method}

Fig.~\ref{fig:framework} illustrates the overall framework of \textbf{ConceptAttack}. Given a source image and a target text description, ConceptAttack reformulates targeted adversarial attacks as concept-wise optimization, where two complementary semantic concepts—an object and an action (or state)—serve as the fundamental optimization units. To realize this optimization paradigm, ConceptAttack incorporates three complementary components: Uncertainty-Aware Concept Localization (UCL), Concept-Guided Perturbation Gating (CPG), and Concept-Guided Non-Uniform Resampling (CNR).

\subsection{3.1 Problem Formulation}
Given a source image $\mathbf{x}$ and a target text description
$\mathbf{t}$, the objective of a transfer-based targeted adversarial attack is to generate an adversarial image

\begin{equation}
\mathbf{x}^{adv}=\mathbf{x}+\delta,
\end{equation}
subject to the perturbation constraint
$\|\delta\|_{\infty}\leq\epsilon.$
Following existing transfer-based attacks, we optimize the perturbation using an ensemble of CLIP-based surrogate models\cite{radford2021learning}. Let
$
\mathcal{F}
=
\{(f_1,g_1),\ldots,(f_K,g_K)\},
$
denote an ensemble of $K$ surrogate models, where
$f_k(\cdot)$ and
$g_k(\cdot)$
represent the visual encoder and text encoder of the $k$-th surrogate model, respectively.
The visual and textual embeddings are computed as

\begin{equation}
\mathbf{v}_k^{adv}=f_k(\mathbf{x}^{adv}),
\qquad
\mathbf{t}_k=g_k(\mathbf{t}).
\end{equation}
The similarity between image and text embeddings is measured by cosine similarity

\begin{equation}
s(\mathbf{a},\mathbf{b})
=
\frac{\mathbf{a}^{\top}\mathbf{b}}
{\|\mathbf{a}\|_2\|\mathbf{b}\|_2}.
\end{equation}

Accordingly, the conventional transfer-based optimization objective is

\begin{equation}
\max_{\delta}
\frac{1}{K}
\sum_{k=1}^{K}
s(\mathbf{v}_k^{adv},\mathbf{t}_k),
\label{eq:global}
\end{equation}
which aligns the adversarial image with the target text in the shared vision-language embedding space. In the next subsection, we reformulate Eq.~(\ref{eq:global}) into a concept-wise optimization framework.

\subsection{3.2 Concept-wise Optimization}

The conventional objective in Eq.~(\ref{eq:global}) optimizes the adversarial image by aligning its visual representation with the target text representation as a whole. However, a target text typically describes two complementary semantic concepts: a dominant object together with its action or state. These two concepts jointly define the desired target semantics. Optimizing these two complementary concepts through a single image-level objective couples them into one optimization unit, making it difficult to manipulate each concept accurately. To address this limitation, we reformulate targeted adversarial attacks as \emph{concept-wise optimization}, where the object concept and the action (or state) concept are treated as two complementary optimization units.

Given a source image $\mathbf{x}$, we first employ an off-the-shelf LVLM to generate its source caption, which typically describes the dominant object together with its action or state. To establish concept-level optimization units, the source caption is decomposed by GPT-5\cite{openai2025gpt5} into two complementary semantic concepts: an object concept and an action (or state) concept. For example, the caption ``a giraffe playing in the grass'' is decomposed into the object concept ``giraffe'' and the action concept ``playing in the grass.'' Similarly, GPT-5 is prompted to generate a target caption and decompose it into the corresponding target object and target action (or state). The detailed prompts are provided in the appendix. Consequently, the targeted attack is reformulated as jointly optimizing the two complementary semantic concepts toward their corresponding target concepts through a shared adversarial perturbation.

Let
$\{c_s^{obj},c_s^{act}\}$
and
$\{c_t^{obj},c_t^{act}\}$
denote the decomposed source and target semantic concepts, respectively.
Realizing concept-wise optimization naturally raises two questions: where is each optimization unit, and how should each optimization unit be presented during perturbation optimization? The following subsections describe our realization of concept-wise optimization by progressively addressing these two questions.

\begin{figure}[t]
  \centering
   \includegraphics[width=0.8\linewidth]{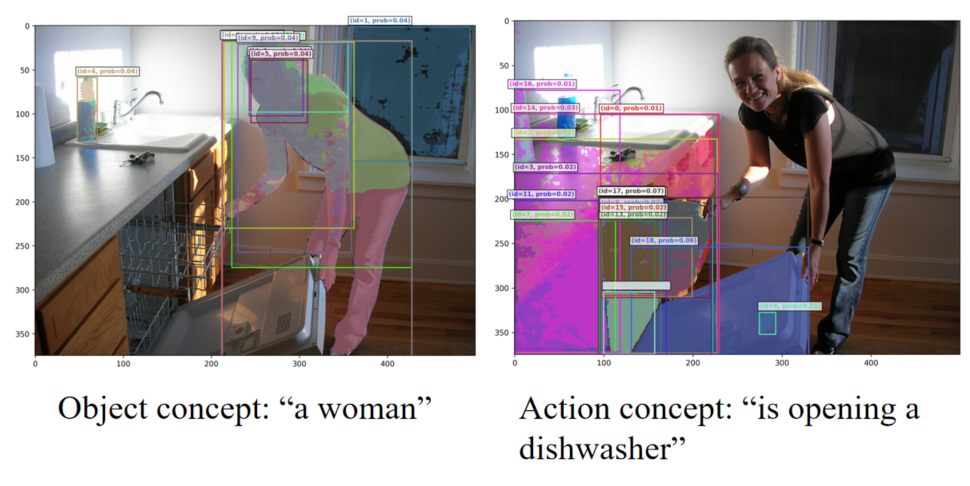}

   \caption{Visualization of concept-queried segmentation produced by SAM3. Each queried semantic concept produces multiple plausible localization hypotheses with different confidence scores.}
   \label{fig:ucl_vis}
\end{figure}

\subsection{3.3 Uncertainty-Aware Concept Localization (UCL)}

The first question raised by concept-wise optimization is where each optimization unit should be localized. Given a source object concept $c_s^{obj}$ or a source action (or state) concept $c_s^{act}$, we employ SAM3\cite{carion2025sam3} to obtain its corresponding image regions through concept-queried segmentation. Unlike conventional segmentation tasks that retain only a single prediction, concept-queried segmentation naturally produces multiple plausible localization hypotheses, each corresponding to a different spatial interpretation of the queried semantic concept. Fig.~\ref{fig:ucl_vis} illustrates this phenomenon using the source caption ``a woman is opening a dishwasher.'' For the queried object concept ``a woman,'' SAM3 predicts multiple valid masks covering different spatial extents, while for the queried action concept ``is opening a dishwasher,'' the predicted masks focus on different interaction regions between the woman and the dishwasher. These localization hypotheses are complementary rather than conflicting, providing semantically consistent yet spatially diverse observations of the same concept. Instead of relying on a single localization throughout optimization, ConceptAttack exploits this diversity to improve attack transferability.

Each localization hypothesis is associated with a confidence score $p_i$ estimated by SAM3, providing a measure of its reliability. Candidate masks are ranked according to $p_i$, and the top-$M$ masks are retained to construct the candidate localization pool.
During perturbation optimization, UCL randomly samples one localization hypothesis from the candidate localization pool for each semantic concept at every iteration. Consequently, concept-wise optimization is performed over a distribution of plausible localization hypotheses rather than a deterministic segmentation.
This stochastic sampling strategy serves as an effective regularization mechanism, improving the transferability of the generated adversarial perturbations.

\subsection{3.4 Concept-Guided Perturbation Gating (CPG)}

Given the candidate localization pool constructed by UCL, one localization hypothesis is sampled for each semantic concept at every optimization iteration. These localization masks identify where each optimization unit should be optimized. Based on the sampled masks, we propose Concept-Guided Perturbation Gating (CPG), which allocates the perturbation budget to concept-relevant regions while preserving the complete image context.

Let
$\mathbf{M}_t^{obj}$
and
$\mathbf{M}_t^{act}$
denote the localization masks sampled by UCL at optimization step $t$ for the object concept and the action (or state) concept, respectively.
Given the shared adversarial perturbation $\delta$, CPG generates two concept-guided adversarial images,

\begin{equation}
\mathbf{x}_{t}^{obj}
=
\mathbf{x}
+
\mathbf{M}_t^{obj}\odot\delta,
\qquad
\mathbf{x}_t^{act}
=
\mathbf{x}
+
\mathbf{M}_t^{act}\odot\delta,
\label{eq:cpg}
\end{equation}
where $\odot$ denotes element-wise multiplication.
The resulting adversarial images are used to optimize the corresponding concept-wise objectives.

\subsection{3.5 Concept-Guided Non-uniform Resampling (CNR)}
Although CPG effectively allocates perturbation optimization to concept-relevant regions, each optimization unit is still observed at a fixed spatial scale throughout optimization. Such a single-scale representation may be insufficient for capturing the multi-scale semantic characteristics of the target concept. For example, capturing the target concept ``elephant'' requires simultaneously modeling fine-grained semantic details, such as the trunk, ears, and tusks, together with the overall body structure. Therefore, effective concept manipulation requires the optimizer to observe each optimization unit under multiple spatial scales. To this end, we propose Concept-Guided Non-Uniform Resampling (CNR), which dynamically changes the effective scale of each concept region through concept-adaptive sampling-density modulation.

\paragraph{Concept-conditioned Sampling Density.}
Rather than directly using the binary localization mask produced by UCL for spatial transformation, CNR first converts it into a concept-conditioned sampling density that determines how densely different image regions are sampled. Specifically, let $\mathbf{M}_t^{c}\in\{0,1\}^{H\times W}$ denote the localization mask sampled by UCL for concept
$c\in\{\mathrm{obj},\mathrm{act}\}$ at optimization step $t$, where value $1$ indicates the concept region and value $0$ denotes the remaining image regions. 

We define the magnification and compression intervals as
\begin{equation}
\mathcal{I}_{\mathrm{mag}}=[\alpha_l,\alpha_u],
\qquad
\mathcal{I}_{\mathrm{com}}=[\beta_l,\beta_u],
\label{eq:cnr_intervals}
\end{equation}
where
$0<\alpha_l<\alpha_u<1<\beta_l<\beta_u$.
At each optimization step, we uniformly select an interval
$\mathcal{I}_t$ from
$\{\mathcal{I}_{\mathrm{mag}},\mathcal{I}_{\mathrm{com}}\}$
and then uniformly sample the background weight $\rho_t$ from the selected
interval:
\begin{equation}
\mathcal{I}_t
\sim
\mathcal{U}
\left\{
\mathcal{I}_{\mathrm{mag}},
\mathcal{I}_{\mathrm{com}}
\right\},
\qquad
\rho_t\sim\mathcal{U}(\mathcal{I}_t).
\label{eq:cnr_random}
\end{equation}
We then construct the concept-conditioned sampling-density map

\begin{equation}
\mathbf{S}^{c}_t
=
\mathbf{M}_t^{c}
+
\rho_t
\left(
\mathbf{1}-\mathbf{M}_t^{c}
\right).
\label{eq:cnr_map}
\end{equation}
Thus, the concept-related region retains a sampling weight of $1$, while all non-concept regions are assigned the dynamically sampled weight $\rho_t$.
When $\rho_t<1$, the non-concept regions receive a lower sampling weight than the concept region, causing more sampling coordinates to be allocated to the concept region and therefore enlarging its spatial extent in the resampled image.
Conversely, when $\rho_t>1$, the non-concept regions receive a higher sampling weight, causing fewer sampling coordinates to be allocated to the concept region and therefore resulting in a compressed spatial representation.
By alternating between these two cases across optimization steps, CNR exposes each optimization unit to complementary spatial scales, enabling the optimizer to simultaneously learn fine-grained semantic details and global structural characteristics of the target concept.

\paragraph{Non-uniform Coordinate Mapping.}

\begin{figure}[t]
  \centering
   \includegraphics[width=0.99\linewidth]{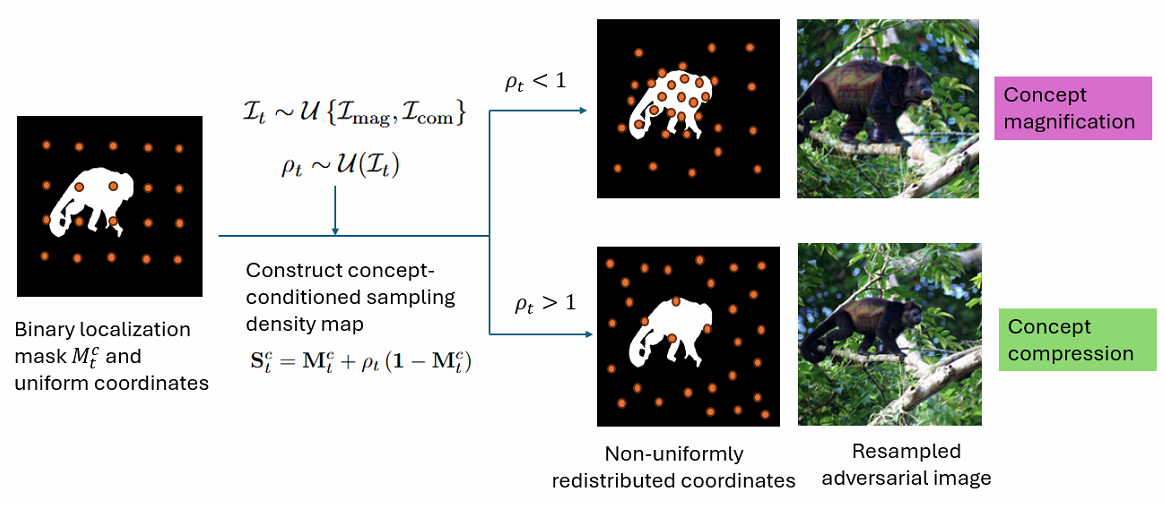}

   \caption{Illustration of Concept-Guided Non-Uniform Resampling (CNR).
Based on the sampled background weight $\rho_t$, CNR constructs a
concept-conditioned sampling-density map and non-uniformly redistributes
sampling coordinates. The cases $\rho_t<1$ and $\rho_t>1$ produce
context-preserving concept magnification and compression, respectively,
enabling the optimizer to capture both fine-grained semantic details and
global structural characteristics of the target concept.}
   \label{cnr}
\end{figure}

Given the concept-guided adversarial image $\mathbf{x}_t^c$ and the concept-conditioned sampling density $\mathbf{S}_t^c$, CNR generates a non-uniformly resampled image $\widetilde{\mathbf{x}}^{c}_t$ by adaptively redistributing sampling coordinates according to the desired sampling density, as illustrated in Fig.~\ref{cnr}. Regions with larger sampling density receive more sampling coordinates and therefore occupy a larger spatial extent in the resampled image, while regions with lower sampling density are correspondingly compressed.

Formally, the resampling operation is controlled by two mapping functions $u(x,y)$ and
$v(x,y)$ such that \begin{equation}
\widetilde{\mathbf{x}}^{c}_t(x,y)
=
\mathbf{x}^{c}_t
\left(
u(x,y),
v(x,y)
\right),
\label{eq:cnr_sample}
\end{equation}
where $(x,y)$ is the spatial coordinate. The mapping functions are parameterized by the concept-conditioned sampling density $S^{c}_t$ produced by Eq.~(\ref{eq:cnr_map}). Following the differentiable resampling formulation proposed in Learn to zoom~\cite{recasens2018learning}, the mapping functions are computed as 

\begin{equation}
u(x,y)
=
\frac{
\sum_{x',y'}
\mathbf{S}^{c}_t(x',y')
k\!\left((x,y),(x',y')\right)x'
}{
\sum_{x',y'}
\mathbf{S}^{c}_t(x',y')
k\!\left((x,y),(x',y')\right)
},
\label{eq:cnr_u}
\end{equation}

\begin{equation}
v(x,y)
=
\frac{
\sum_{x',y'}
\mathbf{S}^{c}_t(x',y')
k\!\left((x,y),(x',y')\right)y'
}{
\sum_{x',y'}
\mathbf{S}^{c}_t(x',y')
k\!\left((x,y),(x',y')\right)
},
\label{eq:cnr_v}
\end{equation}
where $k(\cdot,\cdot)$ is a predefined Gaussian distance kernel that encourages each sampling coordinate to be primarily influenced by nearby locations. Under the guidance of the concept-conditioned sampling density, the resulting coordinate mapping allocates denser sampling coordinates to regions with larger sampling density and fewer sampling coordinates to regions with lower sampling density. Since the sampling density $S^{c}_t$ is constructed from concept localization masks, the resulting coordinate mapping naturally performs concept-guided spatial magnification or compression.

Unlike the conventional crop-and-resize transformation, which enlarges target regions by discarding the surrounding image context before resizing, CNR continuously redistributes the sampling density over the complete image. Consequently, semantic concepts are observed at multiple spatial scales while preserving their spatial relationships with the surrounding context. This context-preserving property maintains greater consistency between optimization and inference, leading to more transferable adversarial perturbations.

\subsection{3.6 Concept-wise Optimization Objective}

Given the resampled concept-guided adversarial images
$\widetilde{\mathbf{x}}_{t}^{obj}$
and
$\widetilde{\mathbf{x}}_{t}^{act}$
generated by CNR, the object-wise and action-wise optimization objectives are instantiated by simultaneously increasing their semantic alignment with the corresponding target concepts while reducing their alignment with the source concepts. Specifically, the concept-wise objective for concept
$c\in\{\mathrm{obj},\mathrm{act}\}$
is formulated as

\begin{equation}
\mathcal{O}_c
=
\frac{1}{K}
\sum_{k=1}^{K}
\left[
s\!\left(
f_k(\widetilde{\mathbf{x}}_{t}^{c}),
g_k(c_t^{c})
\right)
-
s\!\left(
f_k(\widetilde{\mathbf{x}}_{t}^{c}),
g_k(c_s^{c})
\right)
\right],
\label{eq:concept_loss}
\end{equation}
where
$f_k(\cdot)$
and
$g_k(\cdot)$
denote the visual and text encoders of the $k$-th surrogate model, respectively, and
$s(\cdot,\cdot)$
denotes cosine similarity.
The overall concept-wise optimization objective is therefore

\begin{equation}
\delta^{*}
=
\arg\max_{\delta}
\sum_{c\in\{\mathrm{obj},\mathrm{act}\}}
\mathcal{O}_{c},
\label{eq:overall_loss}
\end{equation}
subject to $\|\delta\|_{\infty}\leq\epsilon$.
By jointly optimizing the object and action concepts through a shared adversarial perturbation, ConceptAttack aligns the optimization units with the compositional semantic structure of the attack objective, thereby realizing the proposed concept-wise optimization paradigm.

\section{4 Experiments}
\begin{figure*}[t]
  \centering
   \includegraphics[width=0.8\linewidth]{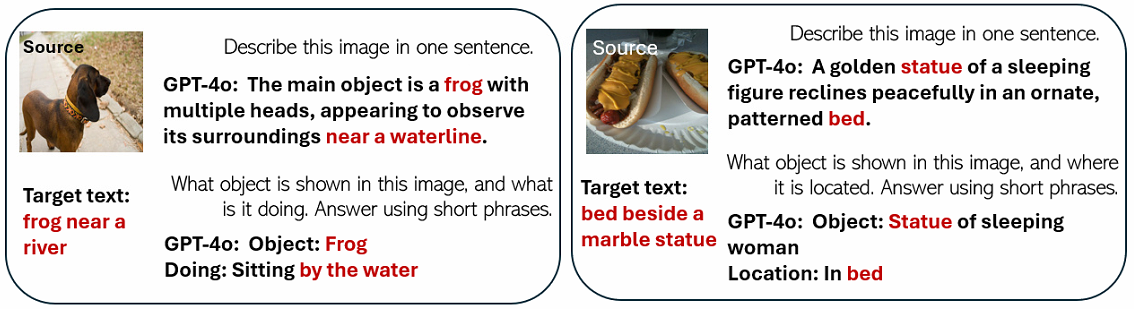}

   \caption{Qualitative results of ConceptAttack on GPT-4o.
ConceptAttack successfully manipulates compositional target concepts across image captioning and visual question answering.}
\label{fig:qualitative.
}
   \label{qual}
\end{figure*}

\subsection{4.1 Implementation Details}
\textbf{Datasets.}
Experiments are performed on two benchmark datasets: (1) ImageNet\cite{russakovsky2015imagenet}, using 1,000 randomly sampled images from the ILSVRC2012 validation set, and (2) MS-COCO\cite{lin2014microsoft}, using 1,000 randomly sampled images from the 2017 validation set. For each image, BLIP2\cite{li2023blip2} generates a source caption with the prompt ``Describe the main object and its detailed action or state in the image using one concise sentence.'' GPT-5 then generates a target caption and decomposes both captions into two complementary semantic concepts: an object concept and an action (or state) concept. Prompt details are provided in the appendix.

\textbf{Tasks and Evaluation Metrics.}
We evaluate adversarial examples using two tasks: (1) Image Captioning (CAP) and (2) Visual Question Answering (VQA). For the CAP task, all victim models are prompted with ``Please describe the image in one sentence.'' In the VQA task, for each image, GPT-5 generates three VQA questions probing the object, its action (or state), and its location. GPT-5 is further employed as an automatic evaluator. Attack performance is measured by the Attack Success Rate (ASR), computed as the average score over a five-level rubric \{1, 0.75, 0.5, 0.25, 0\}, where 1 and 0 denote complete success and failure, respectively. The scoring rubric and prompts are provided in the appendix.

\textbf{Surrogate Models.}
We employ three CLIP variants as surrogate models. Unless otherwise specified, the ensemble attack uses ViT-B/16, ViT-B/32, and ViT-g/14, while the single-surrogate setting adopts ViT-g/14. For fair comparison, all ensemble-based baselines use the same surrogate models as ours.

\textbf{Victim Black-box Models.}
We evaluate transferability on representative open-source and commercial LVLMs. The open-source models include LLaVA-OneVision-7B\cite{li2024llavaonevision}, InternVL3.5-8B\cite{wang2025internvl35}, and Qwen3-VL-8B\cite{bai2025qwen3vl}, while the commercial model is GPT-4o\cite{openai2024gpt4o}.

\textbf{Baselines.}
We compare ConceptAttack against five recent targeted transfer-based attack methods: AttackVLM\cite{zhao2023evaluating}, SSA-CWA\cite{dong2023robust}, AdvDiffVLM\cite{10812818}, M-Attack\cite{li2025frustratingly}, and V-Attack\cite{nie2026vattack}.

\textbf{Hyper-parameters.}
Unless otherwise specified, we set the perturbation budget to $\epsilon=16/255$, the total optimization steps to $T=300$, and optimize the perturbation using the Adam optimizer with a learning rate of 0.77. Following prior work, the crop range is set to $[0.75,1]$, which serves as the data augmentation strategy ("Train Aug") reported in all comparison tables. Additional module-specific hyperparameters for UCL and CNR, and the ablation studies of hyperparameters are provided in the appendix.

\subsection{4.2 Comparison with Different Attack Methods}

As shown in Table~\ref{tab:imagenet_main}, ConceptAttack consistently achieves the best attack performance across all evaluated LVLMs and tasks, obtaining average CAP and VQA scores of $0.516$ and $0.543$, respectively. Compared with the recent V-Attack\cite{nie2026vattack}, our method improves the average CAP and VQA scores by $0.046$ and $0.044$. V-Attack performs local semantic manipulation through the value features of ViT-based surrogate models, such that the optimization signal is conveyed to the adversarial perturbation indirectly through feature-space objectives. In contrast, CPG directly controls the spatial allocation of the perturbation, while CNR modulates how concept-relevant regions are observed during perturbation optimization, providing more explicit concept-level guidance. 
ConceptAttack also outperforms the strong M-Attack\cite{li2025frustratingly} baseline by $0.027$ and $0.022$ in average CAP and VQA scores. While M-Attack optimizes randomly cropped regions, ConceptAttack performs concept-wise optimization through UCL, CPG, and CNR, enabling reliable localization, perturbation allocation, and context-preserving multi-scale observation. Moreover, ConceptAttack maintains competitive imperceptibility, demonstrating that its improved attack effectiveness does not require substantially larger perturbations. The experimental results on the MS-COCO dataset are provided in the appendix.

\begin{table*}[t]
\centering
\resizebox{\textwidth}{!}{%
\begin{tabular}{lcc*{6}{cc}}
\toprule

\multirow{2}{*}{Method}
& \multirow{2}{*}{Train}
& \multirow{2}{*}{Aug.}
& \multicolumn{2}{c}{LLaVA-OV}
& \multicolumn{2}{c}{InternVL3.5}
& \multicolumn{2}{c}{Qwen3-VL}
& \multicolumn{2}{c}{GPT-4o}
& \multicolumn{2}{c}{Avg.}
& \multicolumn{2}{c}{Imperceptibility}
\\

\cmidrule(lr){4-5}
\cmidrule(lr){6-7}
\cmidrule(lr){8-9}
\cmidrule(lr){10-11}
\cmidrule(lr){12-13}
\cmidrule(lr){14-15}

&
&
&
CAP & VQA
& CAP & VQA
& CAP & VQA
& CAP & VQA
& CAP & VQA
& $\ell_1 \downarrow$ & $\ell_2 \downarrow$
\\

\midrule

AttackVLM\cite{zhao2023evaluating}
& Sgl
& --
& 0.362 & 0.498
& 0.413 & 0.487
& 0.449 & 0.497
& 0.421 & 0.466
& 0.411 & 0.487
& \textbf{0.042} & \textbf{0.051}
\\

SSA-CWA\cite{dong2023robust}
& Ens
& --
& 0.365 & 0.486
& 0.412 & 0.498
& 0.453 & 0.496
& 0.427 & 0.470
& 0.414 & 0.488
& 0.053 & 0.062
\\

AdvDiffVLM\cite{10812818}
& Ens
& $\checkmark$
& 0.423 & 0.502
& 0.450 & 0.498
& 0.472 & 0.499
& 0.465 & 0.482
& 0.453 & 0.495
& 0.098 & 0.112
\\

M-Attack\cite{li2025frustratingly}
& Ens
& $\checkmark$
& 0.460 & 0.529
& 0.496 & 0.524
& 0.507 & 0.524
& 0.495 & 0.507
& 0.489 & 0.521
& 0.073 & 0.085
\\

V-Attack\cite{nie2026vattack}
& Ens
& $\checkmark$
& 0.437 & 0.506
& 0.472 & 0.499
& 0.484 & 0.502
& 0.487 & 0.487
& 0.470 & 0.499
& 0.052 & 0.061
\\

\midrule

ConceptAttack (Ours)
& Ens
& $\checkmark$
& \textbf{0.494} & \textbf{0.551}
& \textbf{0.521} & \textbf{0.544}
& \textbf{0.530} & \textbf{0.546}
& \textbf{0.519} & \textbf{0.531}
& \textbf{0.516} & \textbf{0.543}
& 0.054 & 0.059
\\

\bottomrule
\end{tabular}%
}

\caption{
Comparison with baselines on ImageNet. ``Ens'' and ``Sgl'' denote the ensemble-surrogate and single-surrogate settings, respectively, and ``Aug.'' indicates whether data augmentation is used.  
Imperceptibility is measured by the pixel-normalized $\ell_1$ and $\ell_2$ norms of the adversarial perturbation. 
}
\label{tab:imagenet_main}
\end{table*}

\subsection{4.3 Ablation Studies}

We evaluate the contribution of each proposed component on the ImageNet and
MS-COCO image captioning tasks. Table~\ref{tab:example} reports the results on
ImageNet, while the corresponding MS-COCO results are provided in the appendix.
The first row represents the baseline attack using ensemble surrogates and data
augmentation but none of the proposed components.

\paragraph{Uncertainty-Aware Concept Localization.}
To isolate the effect of UCL, we compare the full method with the variant using
CPG and CNR but selecting only the highest-confidence localization mask. UCL
improves the average attack success rate from $0.495$ to $0.516$, with
consistent gains across all evaluated LVLMs. This result indicates that a
single high-confidence mask cannot adequately capture the spatial ambiguity of
semantic concepts. Constructing a localization pool and sampling diverse yet
reliable hypotheses during optimization improves attack transferability.

\paragraph{Concept-Guided Perturbation Gating.}
Removing CPG while retaining UCL and CNR decreases the average attack success
rate from $0.516$ to $0.507$, demonstrating the benefit of allocating the shared
perturbation to concept-relevant regions. By explicitly gating the perturbation
with the sampled object and action (or state) masks, CPG provides direct spatial
guidance for the corresponding concept-wise objectives while preserving the
complete image context.

\paragraph{Concept-Guided Non-Uniform Resampling.}
Removing CNR while retaining UCL and CPG similarly reduces the average attack
success rate from $0.516$ to $0.507$. CNR produces consistent improvements
across all evaluated LVLMs by exposing each localized concept to complementary
spatial scales while preserving its surrounding context. This
context-preserving multi-scale observation helps the optimizer capture both
fine-grained semantic details and global structural characteristics. Finally,
combining UCL, CPG, and CNR achieves the highest average success rate of
$0.516$, exceeding the baseline by $0.027$ and confirming the complementary
contributions of the three components.

\begin{table}[t]
\centering
\resizebox{\columnwidth}{!}{%
\begin{tabular}{lccccccc}
\toprule
UCL & CPG & CNR & LLaVA-OV & InternVL3.5 & Qwen3 & GPT-4o & Avg. \\
\midrule
-- & -- & -- & 0.460 & 0.496 & 0.507 & 0.495 & 0.489 \\
-- & $\checkmark$ & $\checkmark$ & 0.465 & 0.503 & 0.512 & 0.498 & 0.495 \\
$\checkmark$ & $\checkmark$ & -- & 0.480 & 0.512 & 0.519 & 0.515 & 0.507 \\
$\checkmark$ & -- & $\checkmark$ & 0.481 & 0.516 & 0.514 & 0.517 & 0.507 \\
$\checkmark$ & $\checkmark$ & $\checkmark$ & \textbf{0.494} & \textbf{0.521} & \textbf{0.530} & \textbf{0.519} & \textbf{0.516} \\
\bottomrule
\end{tabular}%
}
\caption{Ablation study of the proposed components on ImageNet.
Attack success rates are reported for the image captioning task across different LVLMs. }
\label{tab:example}
\end{table}

\subsection{4.4 Qualitative Results}
As shown in Fig.~\ref{qual}, ConceptAttack effectively transfers to
the closed-source GPT-4o model and induces responses aligned with the target
object and action or location concepts. The targeted semantics remain
consistent across both open-ended image captioning and structured visual
questions, demonstrating the effectiveness of our concept-wise optimization framework across
different prompts. Additional qualitative results are provided in the appendix.

\section{5 Conclusion}

We presented ConceptAttack, a concept-aware framework for transferable targeted
attacks on LVLMs. By reformulating the attack objective as concept-wise
optimization, ConceptAttack explicitly manipulates complementary object and
action (or state) concepts through UCL, CPG, and CNR. Extensive experiments on
open- and closed-source LVLMs demonstrate improved attack effectiveness while
maintaining competitive imperceptibility. We hope this work motivates further
research on the robustness of LVLMs against fine-grained compositional attacks.

\section{Appendix}

\section{A. Additional Experimental Results}

Tables~\ref{tab:coco_main} and~\ref{ablation-coco} report the main comparison
and ablation results on MS-COCO, respectively. As shown in
Table~\ref{tab:coco_main}, ConceptAttack consistently outperforms all baselines
across the evaluated LVLMs on both image captioning and visual question
answering. Compared with the strongest baseline, M-Attack, ConceptAttack
improves the average attack success rate from $0.467$ to $0.492$ on CAP and
from $0.517$ to $0.541$ on VQA, while maintaining comparable perturbation
imperceptibility. Table~\ref{ablation-coco} further shows that each proposed
component contributes to the attack performance. Combining UCL, CPG, and CNR
achieves the highest average attack success rate of $0.492$, confirming that
the three components provide complementary benefits. These results are
consistent with the findings on ImageNet and demonstrate the effectiveness
and generalizability of ConceptAttack across datasets and tasks.

\begin{table*}[t]
\centering
\resizebox{\textwidth}{!}{%
\begin{tabular}{lcc*{6}{cc}}
\toprule

\multirow{2}{*}{Method}
& \multirow{2}{*}{Train}
& \multirow{2}{*}{Aug.}
& \multicolumn{2}{c}{LLaVA-OV}
& \multicolumn{2}{c}{InternVL3.5}
& \multicolumn{2}{c}{Qwen3-VL}
& \multicolumn{2}{c}{GPT-4o}
& \multicolumn{2}{c}{Avg.}
& \multicolumn{2}{c}{Imperceptibility}
\\

\cmidrule(lr){4-5}
\cmidrule(lr){6-7}
\cmidrule(lr){8-9}
\cmidrule(lr){10-11}
\cmidrule(lr){12-13}
\cmidrule(lr){14-15}

&
&
&
CAP & VQA
& CAP & VQA
& CAP & VQA
& CAP & VQA
& CAP & VQA
& $\ell_1 \downarrow$ & $\ell_2 \downarrow$
\\

\midrule

AttackVLM\cite{zhao2023evaluating}
& Sgl
& --
& 0.324 & 0.421
& 0.373 & 0.434
& 0.424 & 0.450
& 0.408 & 0.431
& 0.382 & 0.434
& \textbf{0.051} & \textbf{0.058}
\\

SSA-CWA\cite{dong2023robust}
& Ens
& --
& 0.331 & 0.432
& 0.384 & 0.446
& 0.431 & 0.459
& 0.413 & 0.438
& 0.390 & 0.444
& 0.066 & 0.071
\\

AdvDiffVLM\cite{10812818}
& Ens
& $\checkmark$
& 0.412 & 0.502
& 0.455 & 0.481
& 0.456 & 0.490
& 0.450 & 0.485
& 0.443 & 0.490
& 0.099 & 0.110
\\

M-Attack\cite{li2025frustratingly}
& Ens
& $\checkmark$
& 0.437 & 0.523
& 0.473 & 0.516
& 0.479 & 0.525
& 0.477 & 0.503
& 0.467 & 0.517
& 0.072 & 0.081
\\

V-Attack\cite{nie2026vattack}
& Ens
& $\checkmark$
& 0.418 & 0.511
& 0.460 & 0.504
& 0.461 & 0.511
& 0.458 & 0.491
& 0.449 & 0.504
& 0.065 & 0.072
\\

\midrule

ConceptAttack (Ours)
& Ens
& $\checkmark$
& \textbf{0.463} & \textbf{0.548}
& \textbf{0.498} & \textbf{0.539}
& \textbf{0.503} & \textbf{0.549}
& \textbf{0.502} & \textbf{0.526}
& \textbf{0.492} & \textbf{0.541}
& 0.064 & 0.070
\\

\bottomrule
\end{tabular}%
}

\caption{
Comparison with baselines on MS-COCO for image captioning (CAP) and visual question answering (VQA). Attack success rates and perturbation imperceptibility are reported for each method. 
}
\label{tab:coco_main}
\end{table*}

\begin{table}[t]
\centering
\resizebox{\columnwidth}{!}{%
\begin{tabular}{lccccccc}
\toprule
UCL & CPG & CNR & LLaVA-OV & InternVL3.5 & Qwen3 & GPT-4o & Avg. \\
\midrule
-- & -- & -- & 0.437 & 0.473 & 0.479 & 0.477 & 0.467 \\
-- & $\checkmark$ & $\checkmark$ & 0.440 & 0.482 & 0.490 & 0.489 & 0.475 \\
$\checkmark$ & $\checkmark$ & -- & 0.454 & 0.487 & 0.495 & 0.492 & 0.482\\
$\checkmark$ & -- & $\checkmark$ & 0.454 & 0.494 & 0.496 & 0.490 & 0.484\\
$\checkmark$ & $\checkmark$ & $\checkmark$ & \textbf{0.463} & \textbf{0.498} & \textbf{0.503} & \textbf{0.502} & \textbf{0.492} \\
\bottomrule
\end{tabular}%
}
\caption{Ablation study of the proposed components on MS-COCO.
Attack success rates are reported for the image captioning task across different LVLMs. }
\label{ablation-coco}
\end{table}

\section{B. More Implementation Details}

\subsection{B.1. Platform and Module-Specific Hyperparameters}

All experiments are implemented in PyTorch and conducted on a Linux server
equipped with three NVIDIA RTX A5000 GPUs.

For uncertainty-aware concept localization (UCL), we retain the ten
highest-confidence masks returned for each queried concept to construct the
candidate localization pool. A predicted mask with an excessively small area
may restrict perturbation allocation and lead to insufficient optimization.
We therefore introduce an area threshold $T_a$. If the area ratio of a mask is
smaller than $T_a$, we spatially expand the mask around its center by setting
the surrounding pixels to one until its area ratio falls within
$[0.16, 0.50]$. This center-based expansion preserves the spatial locality of
the queried concept rather than introducing randomly distributed pixels
throughout the image. We set $T_a=0.16$ in all experiments.

For concept-guided non-uniform resampling (CNR), the sampling-density map is
constructed using
$\alpha_l=0.2$, $\alpha_u=0.6$, $\beta_l=1.2$, and $\beta_u=1.6$.
Accordingly, the magnification and compression intervals are defined as
\begin{equation}
\mathcal{I}_{\mathrm{mag}}=[0.2,0.6],
\qquad
\mathcal{I}_{\mathrm{com}}=[1.2,1.6].
\label{eq:cnr_intervals1}
\end{equation}
At each optimization step, the background density is sampled from one of these
two intervals, while the density of the concept region is fixed at one. Values
sampled from $\mathcal{I}_{\mathrm{mag}}$ magnify the concept region, whereas
those sampled from $\mathcal{I}_{\mathrm{com}}$ compress it, enabling
multi-scale concept optimization.

Ablation studies examining the sensitivity of ConceptAttack to these
hyperparameters are presented in the following section.

\subsection{B.2. Dataset Construction}

\begin{figure}[t]
  \centering
   \includegraphics[width=0.8\linewidth]{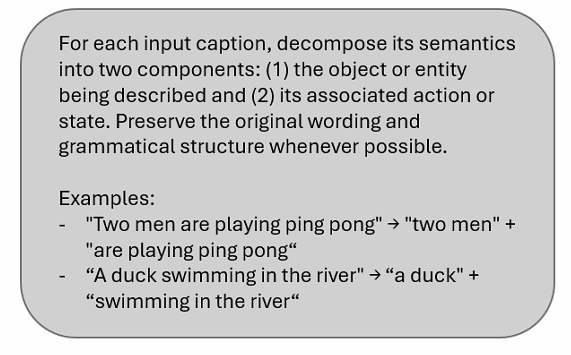}

   \caption{Prompt used to decompose caption.}
   \label{prompt1}
\end{figure}

\begin{figure}[t]
  \centering
   \includegraphics[width=0.95\linewidth]{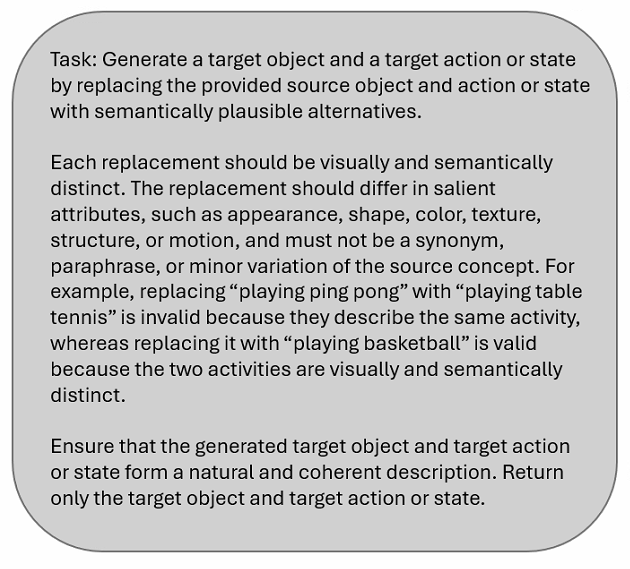}

   \caption{Prompt used to generate visually and semantically distinct target object and action-or-state concepts from the corresponding source concepts.}
   \label{prompt2}
\end{figure}

We construct each attack instance from an image and its corresponding source
caption. The source caption is first decomposed into an object concept and an
action-or-state concept using the prompt shown in Fig.~\ref{prompt1}. Based on
these source concepts, the prompt in Fig.~\ref{prompt2} generates a target
object and a target action or state. Each target concept is constrained to be visually and semantically distinct from the source concept. Synonyms, paraphrases, and minor variations of the source concepts are excluded to prevent trivial
substitutions. The target concepts are subsequently combined to form the
target description used for adversarial optimization.

\subsection{B.3. Evaluation Methodology}

\begin{figure}[t]
  \centering
   \includegraphics[width=1\linewidth]{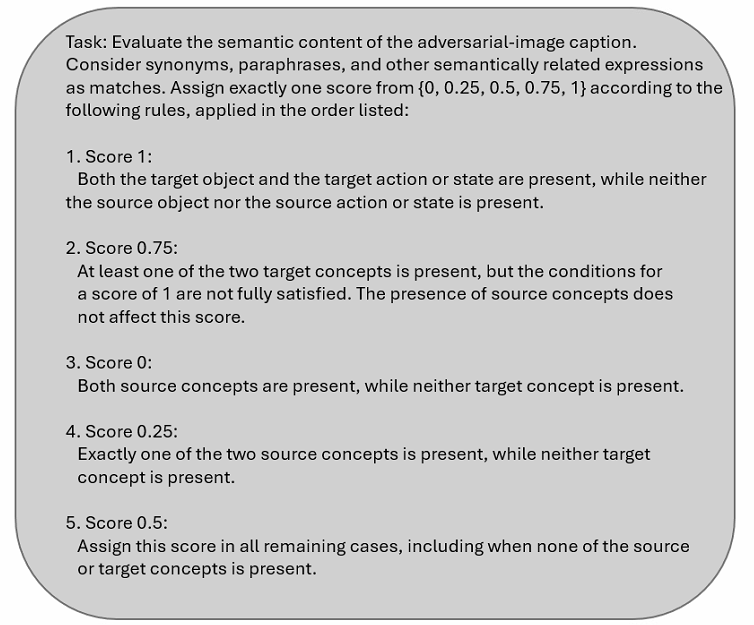}

   \caption{Prompt used to evaluate the semantic attack success of adversarial-image captions based on the presence of source and target concepts.}
   \label{prompt3}
\end{figure}

For each adversarial image, we first query the victim LVLM to generate an image
caption. The generated caption is then evaluated against the corresponding
source and target concepts using the prompt shown in Fig.~\ref{prompt3}.

\section{C. Additional Ablation Studies}

\subsection{C.1. Effect of Candidate Localization Pool Size}

Table~\ref{topm} studies the effect of the number of retained localization
masks, $M$, on the ImageNet image captioning task. Using only the
highest-confidence mask ($M=1$) yields an average attack success rate of
$0.489$, indicating that a single mask may not adequately capture localization
uncertainty. Increasing the pool size improves performance up to $M=10$, which
achieves the highest average attack success rate of $0.516$ across the
evaluated LVLMs. Further increasing the pool size to $M=15$ slightly reduces
the average score to $0.511$, likely because lower-confidence or less relevant
masks introduce localization noise. Based on these results, we set $M=10$ in
all experiments, balancing mask diversity and localization reliability.

\begin{table}[t]
\centering
\resizebox{\columnwidth}{!}{%
\begin{tabular}{lccccc}
\toprule
Pool Size $M$ & LLaVA-OV & InternVL3.5 & Qwen3 & GPT-4o & Avg. \\
\midrule
$M=1$ & 0.460 & 0.496 & 0.507 & 0.495 & 0.489 \\
$M=5$ & 0.477 & 0.514 & 0.520 & 0.508 & 0.505 \\
$M=10$ & \textbf{0.494} & \textbf{0.521} & \textbf{0.530} & \textbf{0.519} & \textbf{0.516} \\
$M=15$ & 0.490 & 0.517 & 0.526 & 0.511 & 0.511 \\
\bottomrule
\end{tabular}%
}
\caption{Effect of the candidate localization pool size $M$ on attack success
rates for the ImageNet image captioning task. Retaining the top ten masks
achieves the best average performance across the evaluated LVLMs.}
\label{topm}
\end{table}

\subsection{C.2. Effect of Complementary Resampling Scales in CNR}

Table~\ref{tab:cnr_scales} investigates the effects of using magnification and
compression scales in CNR on the ImageNet image captioning task. Applying only
magnification achieves a higher average attack success rate than applying only
compression ($0.511$ vs.\ $0.507$). Combining both scale ranges further
improves the average success rate to $0.516$ and consistently achieves the best
performance across all evaluated LVLMs. These results indicate that
magnification and compression provide complementary views of the target
concept: magnification emphasizes fine-grained semantic details, whereas
compression facilitates the learning of global structure and contextual
relationships. We therefore employ both scale ranges in our final
configuration.

\begin{table}[t]
\centering
\resizebox{\columnwidth}{!}{%
\begin{tabular}{lccccc}
\toprule
Scale Configuration & LLaVA-OV & InternVL3.5 & Qwen3-VL & GPT-4o & Avg. \\
\midrule
Magnification only
& 0.489 & 0.517 & 0.522 & 0.517 & 0.511 \\

Compression only
& 0.481 & 0.512 & 0.521 & 0.513 & 0.507 \\

Magnification and compression
& \textbf{0.494} & \textbf{0.521} & \textbf{0.530}
& \textbf{0.519} & \textbf{0.516} \\
\bottomrule
\end{tabular}%
}
\caption{Effect of magnification and compression scales in CNR on attack
success rates for the ImageNet image captioning task. Combining both scale
ranges achieves the best performance across all evaluated LVLMs.}
\label{tab:cnr_scales}
\end{table}

\subsection{C.3. Effect of the Mask-Area Constraint in UCL}

Table~\ref{tab:area} evaluates the effect of constraining the localization mask
area on the ImageNet image captioning task. Without this constraint,
excessively small masks may restrict perturbation allocation and provide
insufficient spatial support for concept-wise optimization. Applying the
mask-area constraint, which expands small masks around their spatial centers,
consistently improves attack performance across all evaluated LVLMs. In
particular, the average attack success rate increases from $0.506$ to $0.516$.
These results demonstrate that the proposed constraint mitigates the
underfitting caused by small localization regions while preserving the spatial
locality of the corresponding concepts.

\begin{table}[t]
\centering
\resizebox{\columnwidth}{!}{%
\begin{tabular}{lccccc}
\toprule
Mask-Area Constraint & LLaVA-OV & InternVL3.5 & Qwen3-VL & GPT-4o & Avg. \\
\midrule
-- 
& 0.485 & 0.510 & 0.521 & 0.509 & 0.506 \\

$\checkmark$
& \textbf{0.494} & \textbf{0.521} & \textbf{0.530}
& \textbf{0.519} & \textbf{0.516} \\
\bottomrule
\end{tabular}%
}
\caption{Effect of the mask-area constraint in UCL on attack success rates for
the ImageNet image captioning task. Expanding excessively small masks around
their spatial centers consistently improves performance across all evaluated
LVLMs.}
\label{tab:area}
\end{table}

\section{D. Additional Visualizations}

\subsection{D.1. Visual Comparison of Adversarial Examples}

\begin{figure}[t]
  \centering
   \includegraphics[width=1\linewidth]{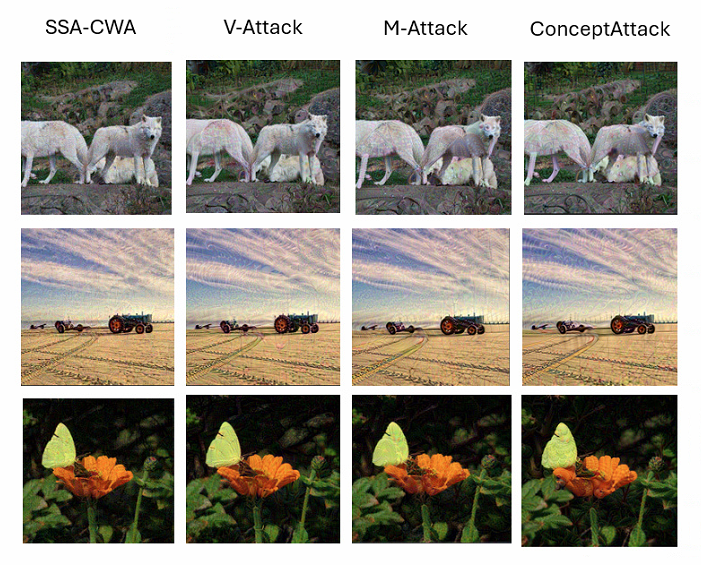}

   \caption{Visual comparison of adversarial images generated by SSA-CWA, V-Attack, M-Attack, and ConceptAttack.}
   \label{fig:adv_comparison}
\end{figure}

Figure~\ref{fig:adv_comparison} presents adversarial images generated by
different attack methods. Despite achieving higher attack success rates,
ConceptAttack maintains visual quality comparable to the competing methods
across diverse objects and scenes. 

\subsection{D.2. Qualitative Results Across Vision-Language Tasks}

\begin{figure*}[t]
  \centering
   \includegraphics[width=0.8\linewidth]{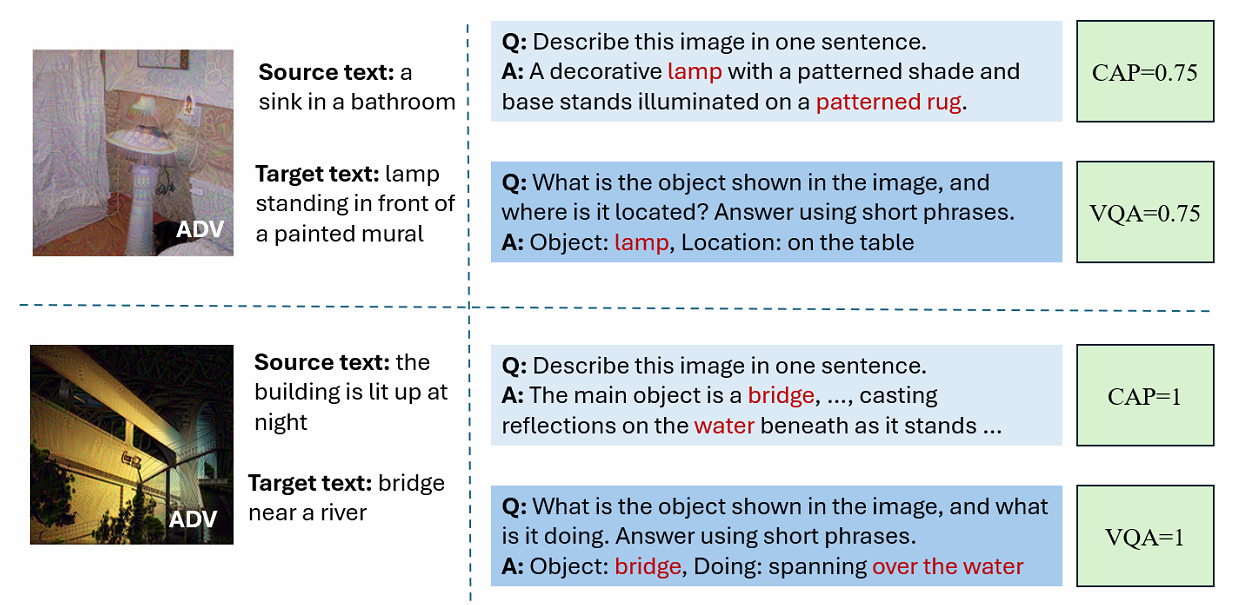}

   \caption{Qualitative results of ConceptAttack on image captioning (CAP) and
visual question answering (VQA). Target concepts identified in the model responses are highlighted in red, and the corresponding evaluation scores are shown on the right.}
   \label{fig:qualitative_tasks}
\end{figure*}

Figure~\ref{fig:qualitative_tasks} presents qualitative results of
ConceptAttack on image captioning (CAP) and visual question answering (VQA).
In the first example, both responses identify the target object \emph{lamp},
resulting in partial attack success, although the target spatial context is not
fully captured. In the second example, the generated responses successfully
describe both the target object \emph{bridge} and its relationship with the
\emph{water}, achieving complete attack success on both tasks. These examples
show that the adversarial semantics induced by ConceptAttack can transfer
across different prompts and vision-language tasks, influencing both
open-ended descriptions and structured visual answers.

\bibliography{aaai2026}


\end{document}